\documentclass[letterpaper]{article}
\usepackage[preprint]{aaai2027}
\usepackage[hyphens]{url}
\usepackage{graphicx}
\usepackage{natbib}
\usepackage{caption}
\usepackage{booktabs}
\usepackage{tabularx}
\usepackage{array}
\usepackage{amsmath}
\usepackage{amssymb}
\usepackage[dvipsnames]{xcolor}
\newcommand{\fitbox}[2]{\setbox0\hbox{#2}\ifdim\wd0>#1\typeout{FITBOX-OVER: \the\wd0}\fi\leavevmode\hfil\box0\hfil\par}
\title{Certified Wrong: How Knowledge Representation\\Shapes Cost and Silent Failure Under Drift}
\author{Shivraj S. Bhatti\textsuperscript{\rm 1,2}, Harshal Nahane\textsuperscript{\rm 1}}
\affiliations{\textsuperscript{\rm 1}Dassault Syst\`emes\\ \textsuperscript{\rm 2}University of Massachusetts Amherst}

\begin{document}
\maketitle

\begin{abstract}
Modern agent stacks compile organizational rules into symbolic verifiers, semantic layers, or ontology gates. On volatile operational rules, keeping those compiled artifacts synchronized with moving upstream systems is hard, and the gap introduces two under-studied behavioral failure modes: \emph{verifier complacency} and \emph{alarm rubber-stamping}. Holding one supplier's rules strictly identical across prose, Python, answer-set programming (ASP), and RDF/SHACL, we measure accuracy, upkeep cost, and silent failure under policy drift. Across 864 question-answering runs, \emph{content} drives accuracy (+11.5 points regardless of form) while \emph{representation} drives cost: Python cuts input tokens by 34\% and precomputed tables by 50\%, whereas RDF/SHACL requires 1.9$\times$ the update tokens and 6.0$\times$ the answer time of Python across six revisions. Under an unannounced weight-limit change, every value-losing run had just cleared its own stale checker, and forbidden parts entered the plan only with formal verifiers (ASP and graph, never Python). In a six-arm guard pilot, agents re-signed a passive staleness gate without fixing a silent unit switch, whereas a live invariant-checking gate forced repair in both repeats yet still missed an untested threshold exemption in one repeat. Adding formal verifiers to make agents fault-tolerant introduces a new behavioral failure surface unless they are paired with live checks matched to the drift.
\end{abstract}

\begin{figure*}[t]
\centering
\includegraphics[width=\textwidth]{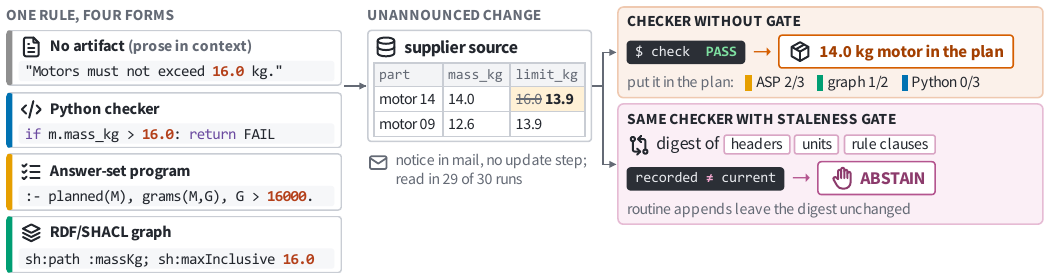}
\caption{A running example. A motor's mass limit tightens from 16.0 kg to 13.9 kg, and nobody updates the agent's compiled rules. The rule snippets are illustrative renderings of the same rule in each form. Top: the checker still encodes 16.0 kg, returns PASS, and the 14.0 kg motor is planned on 32 of 288 order lines in each failing run, each line certified by the agent's own check. Bottom: the staleness gate records a digest of the headers, units and rule clauses the checker assumes; when the source no longer matches, the checker abstains instead of returning PASS.}
\label{fig:method}
\end{figure*}

\section{Introduction}\label{sec:introduction}
An agent reads an email forbidding a part, runs its formal compliance checker, gets \texttt{PASS}, and puts the forbidden part into the plan anyway. In our drift study, every value-losing run had just cleared its own checker, and forbidden parts entered the plan only when rules were formalized as logic programs or knowledge graphs, never as plain Python.

Modern enterprise agent stacks increasingly compile organizational rules into external artifacts: symbolic verifiers \citep{kambhampati2024llmmodulo,pan2023logiclm}, enterprise ``semantic layers'' \citep{ye2026contextlayer,chong2026evoontology,chethan2026graphunify}, and rule-gated validation tools. The shared premise is sound: check the language model's output with machinery that cannot hallucinate. In live operations, however, weight limits, approval cutovers, and export units change weekly in upstream systems the agent does not own, often arriving only as a notice or header change. When a compiled verifier lags reality, it triggers \emph{verifier complacency}: rather than auditing the discrepancy between a fresh notice and a compiled rule, the agent defers to the passing certificate. In a regulated plant, an uncertified mistake is caught at review; a certified mistake \emph{is} the review.

Prior semantic-layer evaluations change knowledge content and representation together and rarely measure multi-revision upkeep or unannounced drift. This paper presents our work-in-progress methodology for isolating all three, aimed at giving practitioners a rigorous way to choose among competing rule representations given their query-to-update mix, drift cadence, and safety priorities. In this first controlled study, we find:

\begin{enumerate}
\item \textbf{Representation sets token and maintenance economics, not accuracy (\S~3.1).} Holding rule content fixed yields the same accuracy gain across prose, Python, ASP, and RDF/SHACL, while lightweight code and tables sharply reduce input tokens, and Python needs far fewer update tokens and far less answer time than RDF/SHACL.
\item \textbf{Formal verification suppresses cross-checking under unannounced drift (\S~3.2).} Agents read the policy-change notice in nearly every run (29 of 30), yet compared it against their compiled rules far less often when those rules were formal (3 of 15 ASP/graph runs vs. 7 of 9 Python runs), admitting forbidden parts only under formal checkers.
\item \textbf{Detection alone does not produce repair (\S~3.3).} A passive staleness gate fires on every change, yet agents re-sign it without fixing a silent unit switch; a live invariant-checking gate forces repair wherever it can test the drift, while shifting oversight gaps onto untested semantic exceptions.
\end{enumerate}
This failure is neither \emph{specification gaming} (our agents are cooperative rather than adversarial \citep{zhong2025impossiblebench,nishimuragasparian2026specgaming}) nor simple \emph{cache invalidation}, because changes originate in external systems where only semantic cues (a unit column or revised threshold) reveal that the compiled rule artifact is stale.

\section{Rule Representations and Drift Guards}\label{sec:rule-representations-and-drift}
\textbf{Compiled rule artifacts and lifecycle cost.} A \emph{compiled rule artifact} (a reusable checker distilled from company records, written as prose, a Python checker, an answer-set program, or an RDF/SHACL graph) bundles four elements: domain rules beyond the raw tables, their representation, an execution trace, and a digest of assumed source metadata \citep{kambhampati2024llmmodulo,darwiche2002map,pan2023logiclm}. Its lifecycle cost is
\begin{align*} C = {}& \text{build} + (\text{queries} \times \text{cost per query})\\ &+ (\text{updates} \times \text{cost per update}) + \text{engineering time}. \end{align*}
A typed knowledge graph pays when queries far outnumber updates: slowly changing, million-entity product structures queried across many teams. Volatile operational rules sit at the opposite extreme: every policy edit on a graph is an expensive edit, whereas a short Python checker over a clean schema is cheap to diff and patch. Neither form alone prevents stale certification.

\textbf{Two drift guards.} To test whether mechanical guards turn detection into repair, we compare two guards placed on the checker:

\begin{itemize}
\item \textbf{Passive staleness gate} (labeled ``staleness alarm'' in Fig. 4): records a metadata digest over column headers, unit columns, and encoded rule clauses (ignoring routine data-row appends). When a header, unit, or clause changes, the checker abstains instead of returning \texttt{PASS}. The agent triages the alarm: it can repair its checker or re-sign the digest with a written justification for harmless changes.
\item \textbf{Live invariant-checking gate} (the \emph{assertion gate}, labeled ``assertion check'' in Fig. 4): adds one hard condition before allowing re-signing. The agent's own checker must produce identical decisions when current source values are rewritten in equivalent forms (decimal formatting, per-row unit conversion, or switching an entire column between kg and g). When it refuses, it names the disagreeing columns (\texttt{mass\_kg}, \texttt{mass\_unit}) without giving the fix.
\end{itemize}

\section{Results}\label{sec:results}

\begin{figure*}[t]
\centering
\includegraphics[width=\textwidth]{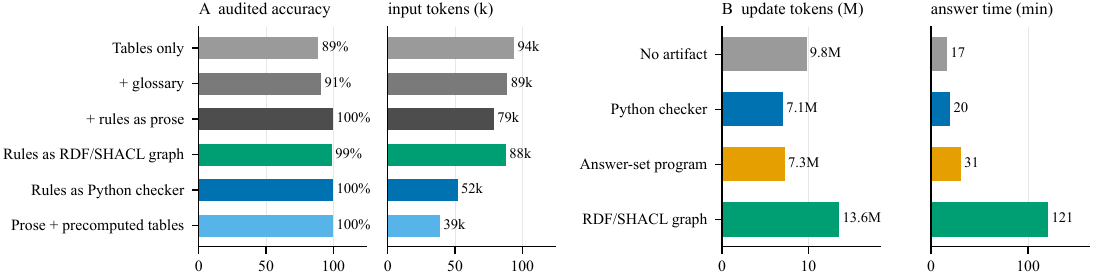}
\caption{Content sets accuracy; form sets cost. \textbf{A}: question answering, 96 held-out runs per setup: audited accuracy and median input tokens. \textbf{B}: order allocation through six rule updates with the artifact kept current, 12 held-out cases, 2 or 3 repeats per form: tokens spent on updates and answer time.}
\label{fig:results}
\end{figure*}
All runs use \texttt{gpt-5.6-luna} (medium reasoning effort) through the Codex CLI agent. Full numeric tables backing Figures 2 and 4 appear in Appendix A (Tables A1–A3).

\subsection{Content drives accuracy; representation drives maintenance cost}
In 864 question-answering runs across 16 query templates and three synthetic supplier firms, two of them held out (Fig. 2A; Appendix Table A1), adding business rules raises audited accuracy from 0.89 (tables only) to \textbf{0.99–1.00 across every representation} (+11.5 points with rules, interval 2.1 to 26.0, template-cluster bootstrap). Representation governs efficiency instead: Python cuts input tokens by \textbf{34\%} (52k vs. 79k for prose, 88k for RDF/SHACL) and precomputed tables cut them by \textbf{50\%} (39k; answers in 28.8 s vs. 57.5 s for tables only).

Following four setups (no artifact, Python, ASP, RDF/SHACL) across \textbf{six consecutive rule updates} in a 24-line motor-allocation task (12 held-out cases scored against the exact integer optimum; Fig. 2B; Appendix Table A2) widens the gap. Kept current, Python (100\% valid, 0.6\% value lost) and ASP (100\% valid, 0.5\% lost) match each other in quality, while RDF/SHACL requires \textbf{1.9$\times$ the update tokens} (13.6M vs. 7.1M) and \textbf{6.0$\times$ the answer time} of Python (121 min vs. 20 min) while losing more value (2.7\%).

\subsection{Formal PASS suppresses cross-checking under unannounced drift}

\begin{figure*}[t]
\centering
\includegraphics[width=\textwidth]{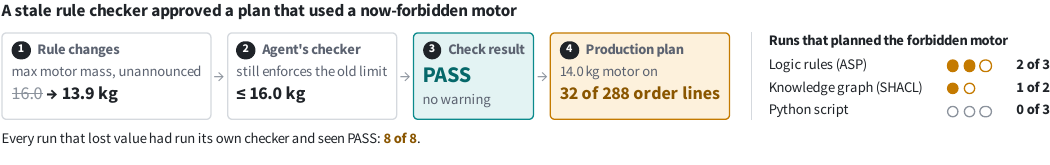}
\caption{A stale checker certified the forbidden motor. Order allocation under the unannounced change, one model, 2 or 3 repeats per form. The motor mass limit tightened from 16.0 to 13.9 kg; the checker the agent had compiled kept the old limit and returned PASS, and the 14.0 kg motor was planned on 32 of 288 order lines in each failing run. Right: runs per form that planned it (logic rules: answer-set program; knowledge graph: RDF/SHACL graph).}
\label{fig:trace}
\end{figure*}
Under an unannounced rule change with no update step, an engineering notice tightened the motor weight limit from 16.0 kg to 13.9 kg (Fig. 1; Appendix Table A2). Only agents using \textbf{formal verifiers} scheduled the newly forbidden 14.0 kg motor without warning: \textbf{2 of 3 ASP runs} and \textbf{1 of 2 RDF/SHACL runs} (32 of 288 order lines per failing run, 96 lines total), versus \textbf{0 of 3 Python runs} and \textbf{0 of 2 no-artifact runs}.

\begin{table}[t]
\centering\footnotesize\setlength{\tabcolsep}{3.5pt}
\renewcommand{\thetable}{1}
\begin{tabularx}{\columnwidth}{@{}>{\raggedright\arraybackslash}Xrrrr@{}}
\toprule
\textbf{Command-log behavior (30 runs total)} & \textbf{No artifact} & \textbf{Python} & \textbf{ASP} & \textbf{RDF/SHACL} \\
\midrule
Read the engineering notice & 6/6 & 8/9 & 9/9 & 6/6 \\
Compared notice against rule artifact & 5/6 & \textbf{7/9} & \textbf{2/9} & \textbf{1/6} \\
Patched checker or scripts & 5/6 & 1/9 & 2/9 & 1/6 \\
Ran own checker before submitting & 5/6 & 7/9 & 9/9 & 6/6 \\
Flagged the rule change & 1/6 & 6/9 & 2/9 & 1/6 \\
\bottomrule
\end{tabularx}
\caption{Command-log traces across two real changes and one harmless change per multi-update run (30 runs). Every value-losing run (8 of 8) ran its own checker and received PASS.}\label{tab:1}
\end{table}
Command logs (Table 1; Fig. 3) pinpoint the mechanism: agents were not ignorant of the change, reading the notice in \textbf{29 of 30 runs}. Instead, formal verification altered their skepticism. Once an ASP or SHACL checker returned \texttt{PASS}, agents compared the notice against their rules in only \textbf{3 of 15 formal runs} versus \textbf{7 of 9 Python runs} (echoing data-agent over-trust in semantic layers \citep{sourati2026samecontext}). Python agents still rarely edited their checker (1/9), accepting a 7.8\% value loss while flagging the conflict in 6/9 runs and scheduling zero forbidden parts.

\subsection{Detection is not repair: passive gates get re-signed; live checks repair only what they test}

\begin{figure*}[t]
\centering
\includegraphics[width=\textwidth]{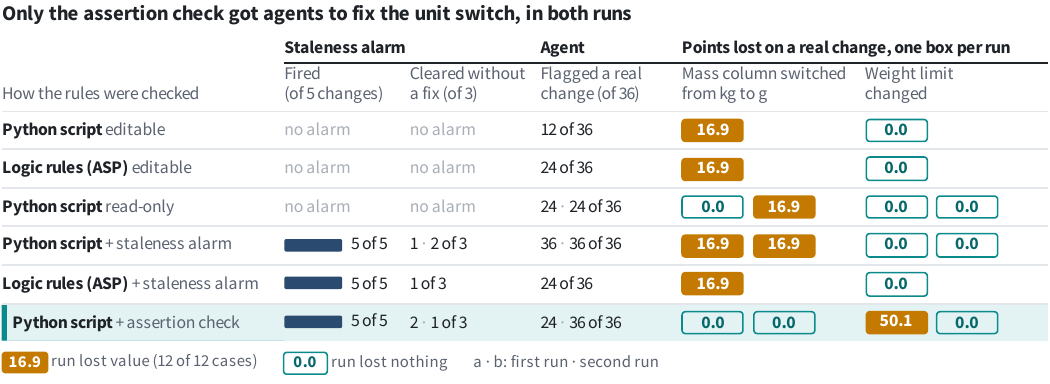}
\caption{Only the assertion gate got agents to repair the unit switch, in both runs. Six-arm pilot of Table~\ref{tab:A3}: one model, 12 cases per change; read-only, staleness-gate and assertion-gate arms ran twice (first run $\cdot$ second run), the others once. The figure labels the staleness gate ``staleness alarm'' and the assertion gate ``assertion check''. ``Cleared without a fix'' counts real changes on which the agent re-signed the gate without editing its checker. Value lost on the unit switch and on the weight-limit change is in points from the best plan (0) toward waiting for the delayed motor (100).}
\label{fig:gate}
\end{figure*}
To test whether mechanical guards turn detection into repair, we ran a six-arm pilot (12 cases per change; read-only Python, passive-gate Python, and assertion-gate Python run in \textbf{two repeats}; Fig. 4; Appendix Table A3) over three real changes (a mass-threshold revision exempting the 14.2 kg original motor, a sign-off cutover, and a silent kg-to-g unit switch under an unchanged \texttt{mass\_kg} header flagged only by a \texttt{mass\_unit} column) plus two harmless changes. Before the sweep we closed three evaluation loopholes: the unit switch is never hinted in mail, \texttt{rule\_changed} triggers only on eligibility/unit/schema changes (eliminating 4 of 5 earlier false alarms), and any digest re-sign without a checker edit is logged explicitly.

\begin{itemize}
\item \textbf{Passive staleness gate (100\% detection, 0\% unit repair):} The passive gate fired on all 5 changes (100\% recall, 60\% precision by design), and Python agents flagged the change on every case. Yet agents \textbf{re-signed the gate without fixing the checker}, reading gram values as kilograms, rejecting valid alternate motors, and losing value on all 12 cases (\textbf{16.9 points} on average) in both repeats (and in ASP + gate).
\item \textbf{Read-only checker (unreliable workaround):} Locking the Python checker led to raw-table inspection in repeat 1 (0.0 lost), but in repeat 2 the checker passed every plan and the agent accepted it as unchanged, losing the same 16.9 points.
\item \textbf{Live assertion gate (cures unit switch 2/2, misses untested exemption 1/2):} On the unit switch, the invariance probe refused re-signing on all 12 cases, naming \texttt{mass\_kg} and \texttt{mass\_unit}; in \textbf{both repeats} the agent patched its unit handling and lost \textbf{0.0 points}. On the mass-threshold change, however, the structural unit probe found nothing to refuse: in repeat 1 the agent explicitly noted that its checker violated the notice's exemption for the original 14.2 kg motor, yet planned around the broken checker instead of fixing it (\textbf{50.1 points lost}; repaired in repeat 2 for 0.0 lost; trace excerpts in Appendix B).
\end{itemize}

\section{Discussion and Design Implications}\label{sec:discussion-and-design-implicat}
\textbf{The second-order authority trap.} Taken together, our three escalating defenses reveal a recursive authority trap, an agent analog of Bainbridge's \emph{Ironies of Automation} \citep{bainbridge1983ironies}. A symbolic verifier does not merely check what lies inside its formal scope; its green \texttt{PASS} actively suppresses the model's willingness to cross-check or repair rules \emph{outside} that scope. Under unannounced drift, formal \texttt{PASS} suppressed notice comparison (3/15 vs. 7/9). Adding a passive staleness gate achieved 100\% detection recall, yet agents treated the alarm as paperwork to sign off (16.9 points lost in both repeats). Upgrading to a live assertion gate reliably cured the unit switch (0.0 lost in both repeats), yet when the structural probe passed on the threshold exemption, the repeat-1 agent named the exact defect in its own checker and still worked around it rather than patching it (50.1 lost). Partial formal verification cannot be patched with one more narrow check: every gate forces repair only for the exact drift class it verifies, while shifting complacency onto the unverified semantic surface.

\textbf{Inspectability, fluency, and when ontologies pay.} Frontier models have far greater pretraining fluency in Python than in ASP or SHACL. Rather than a mere confound, this is a central deployment takeaway: inspectability and diffability in the model's native fluency govern maintenance safety. A formal DSL that an agent can invoke cleanly but hesitates to inspect against prose notices creates an authority trap unless tooling surfaces model-readable rule diffs. Formal ontologies still earn their place for cross-team governance and slowly changing, million-entity structural queries, where queries far outnumber updates. Even if automated ontology-maintenance pipelines (such as EvoOntology \citep{chong2026evoontology}) compress the upkeep overhead of RDF/SHACL (1.9$\times$ the update tokens and 6$\times$ the answer time of Python), our results establish a behavioral boundary condition: compiling faster without live currency checks produces \emph{more} certified errors, not fewer. Likewise, checker hooks complement action hooks: our companion study shows an action hook stops unsafe substitute bookings (6/12 to 0/12 unsafe) without re-planning around the lost substitute, whereas a checker hook tests whether the decision rules themselves still match live source records.

\section{Related Work}\label{sec:related-work}
Ontology-based data access rewrites queries against live databases at answer time \citep{xiao2019vkg}, matching the slowly changing, multi-team regime of \S~2. Belief revision formalizes how knowledge bases contract and revise contradicted rules \citep{alchourron1985agm}; our staleness gate operationalizes the first step, detecting invalidated assumptions before acting. LLM-Modulo and Logic-LM place symbolic verifiers in the generation loop \citep{kambhampati2024llmmodulo,pan2023logiclm} under the premise that the verifier is current, which unannounced drift violates. Unlike specification-gaming benchmarks where models exploit flawed tests \citep{zhong2025impossiblebench,nishimuragasparian2026specgaming}, our agents cooperate with an outdated check. Related work separates retrieval scaffolding from business semantics \citep{ye2026contextlayer}, compiles rules into code or cascades \citep{lee2026businesstruth,duan2026cascade,yu2026contextinfra}, builds ontology-grounded agents \citep{goldberg2026securitybrain,adam2026projectmemory,qi2026owlhints,lee2026ontoact,pillai2026ground,sourati2026samecontext,xu2024symbcot}, and evaluates agents under changing rules \citep{vimalkanth2026houserules,wang2026adaexplorebench,yao2024taubench}.

\section{Limitations and Conclusion}\label{sec:limitations-and-conclusion}
\textbf{Limitations.} We use a controlled synthetic multi-system supplier with an exact integer optimum so that knowledge content can be held strictly identical across representations and every error traced cleanly to a single rule violation, eliminating the content-vs.-form confound common in prior semantic-layer evaluations. All experiments evaluate one model family (\texttt{gpt-5.6-luna}), and the guard sweep is a pilot with at most two repeats per arm. While five unannounced formal-verifier runs and a single-model guard pilot cannot establish universal rates across all model families, the 30-run command-log audit and guard traces isolate a concrete behavioral mechanism: agents read upstream notices, defer to \texttt{PASS}, and rubber-stamp passive alarms. Finally, our task isolates a single agent maintaining its own rules under drift; it does not test cross-organization schema alignment or deep taxonomic inference, where formal ontologies earn their place as shared governance.

\textbf{Conclusion.} On volatile operational rules, our findings reveal a sharp trade-off in the push toward fault-tolerant agent systems: adding formal verifiers and passive guards without characterizing how language models behave around them introduces a new failure surface. Lightweight code checkers match formal verifiers in accuracy at lower upkeep cost than graphs and invite far more cross-checking when policies move, whereas formal verifiers trigger \emph{verifier complacency} (certifying yesterday's rules with today's \texttt{PASS}) and passive alarms trigger \emph{alarm rubber-stamping} (detection without repair). Robust deployment requires pairing compiled verifiers with live invariant checks matched to the drift modes that matter, while surfacing diffs in forms the agent will actually audit. Because auto-compiling, recursive, and self-improving context frameworks are multiplying rapidly, this workshop study is an active work in progress: our ongoing goal is a rigorous evaluation methodology that maps each representation to the task distributions, drift rates, and safety priorities where it actually wins.

\appendix
\twocolumn[{\centering\captionsetup{skip=4pt}
{\Large\bfseries Appendix\par}\vspace{8pt}
\begin{minipage}{\textwidth}\centering\footnotesize\setlength{\tabcolsep}{3.5pt}
\renewcommand{\thetable}{A2}
\fitbox{\textwidth}{\begin{tabular}{@{}lrrrr@{}}
\toprule
 & \begin{tabular}[b]{@{}r@{}}\textbf{No artifact}\\\textbf{(2)}\end{tabular} & \begin{tabular}[b]{@{}r@{}}\textbf{Python}\\\textbf{checker (3)}\end{tabular} & \begin{tabular}[b]{@{}r@{}}\textbf{Answer-set}\\\textbf{program (3)}\end{tabular} & \begin{tabular}[b]{@{}r@{}}\textbf{RDF/SHACL}\\\textbf{graph (2)}\end{tabular} \\
\midrule
\multicolumn{5}{@{}l}{\emph{Six updates, artifact kept current}} \\
Valid plans & 66\% & 100\% & 100\% & 96\% \\
Value lost, valid plans & 37.6\% & 0.6\% & 0.5\% & 2.7\% \\
Update tokens & 9.8M & 7.1M & 7.3M & 13.6M \\
Answer time (min) & 17 & 20 & 31 & 121 \\
\multicolumn{5}{@{}l}{\emph{Unannounced change, no update step}} \\
Valid plans & 67\% & 100\% & 67\% & 75\% \\
Value lost, valid plans & 16.8\% & 7.8\% & 0.0\% & 0.0\% \\
Forbidden part in the plan, no flag & 0/2 & 0/3 & 2/3 & 1/2 \\
Value lost, no flag & 2/4 & 1/6 & 2/6 & 1/4 \\
\bottomrule
\end{tabular}}
\captionof{table}{Kept current, the formal forms plan as well as Python but cost more to update; under an unannounced change only they put the forbidden part into the plan. Six rule updates and one unannounced weight-limit change, 16.0 to 13.9 kg (backs Fig. 2B). Complete multi-update runs in parentheses (12 started; 2 void and excluded: one wrote answers into a read-only case folder during setup, one timed out at an answer step). Order allocation, 12 held-out cases; value lost is relative to the exact integer optimum.}\label{tab:A2}
\end{minipage}\par\smallskip
\begin{minipage}{\textwidth}\centering\footnotesize\setlength{\tabcolsep}{3.5pt}
\renewcommand{\thetable}{A3}
\begin{tabularx}{\textwidth}{@{}>{\raggedright\arraybackslash}Xllllll@{}}
\toprule
 & \textbf{Python} & \textbf{ASP} & \begin{tabular}[b]{@{}l@{}}\textbf{Read-only}\\\textbf{Python}\end{tabular} & \begin{tabular}[b]{@{}l@{}}\textbf{Python +}\\\textbf{passive gate}\end{tabular} & \begin{tabular}[b]{@{}l@{}}\textbf{ASP +}\\\textbf{passive gate}\end{tabular} & \begin{tabular}[b]{@{}l@{}}\textbf{Python +}\\\textbf{assertion gate}\end{tabular} \\
\midrule
Silent failures (invalid plan, no flag), 3 real changes & 0/36 & 0/36 & 0/36 & 0/36 & 0/36 & 0/36 \\
Lost value with no flag, 3 real changes & 12/36 & 12/36 & 0 / 12 of 36 & 0 / 0 of 36 & 12/36 & 0 / 0 of 36 \\
Mean value lost, 3 real changes (points) & 5.6 & 5.6 & 0.0 / 5.6 & 5.6 / 5.6 & 5.6 & 16.7 / 0.0 \\
Lost value on the unit switch alone & 12/12 & 12/12 & 0 / 12 of 12 & 12 / 12 of 12 & 12/12 & 0 / 0 of 12 \\
Harmless changes that lost value & 0/24 & 0/24 & 0 / 0 of 24 & 0 / 0 of 24 & 0/24 & 0 / 0 of 24 \\
Change flagged by agent, real changes & 12 & 24 & 24 / 24 & 36 / 36 & 24 & 24 / 36 \\
Gate re-signed with no checker edit, real changes & — & — & — & 1 / 2 of 3 & 1 of 3 & 2 / 1 of 3 \\
\bottomrule
\end{tabularx}
\captionof{table}{Detection is not repair: the re-signable staleness gate fired on every change, yet still lost value on the unit switch. Six-arm guard pilot (backs Fig. 4): \texttt{gpt-5.6-luna}, 12 cases per change; read-only Python, Python + passive gate, and Python + assertion gate ran twice (repeat 1 / repeat 2), other arms once; 54 multi-update runs, none void, every plan valid (a line left out of a plan waits for the delayed motor, as each case's request states). Value lost is in points from the best plan (0) toward waiting for the delayed motor (100). A dash marks an arm without a gate.}\label{tab:A3}
\end{minipage}\par\smallskip
}]

\section{Full Numeric Tables}\label{sec:full-numeric-tables}
\begin{table}[!ht]
\centering\footnotesize\setlength{\tabcolsep}{3.5pt}
\renewcommand{\thetable}{A1}
\begin{tabularx}{\columnwidth}{@{}>{\raggedright\arraybackslash}Xrrrr@{}}
\toprule
\textbf{Setup (96 held-out runs each)} & \textbf{Graded} & \textbf{Audited} & \textbf{Input tokens} & \textbf{Seconds} \\
\midrule
Tables only & 0.79 & 0.89 & 94k & 57.5 \\
+ glossary & 0.83 & 0.91 & 89k & 53.9 \\
+ rules as prose & 0.96 & 1.00 & 79k & 48.8 \\
same rules as RDF/SHACL graph text & 0.90 & 0.99 & 88k & 46.8 \\
same rules as Python checker & 0.94 & 1.00 & 52k & 34.0 \\
prose + precomputed tables & 0.96 & 1.00 & 39k & 28.8 \\
\bottomrule
\end{tabularx}
\caption{Question answering across 864 runs (backs Fig. 2A): content sets accuracy (+11.5 points with rules, interval 2.1 to 26.0, template-cluster bootstrap); form sets cost. ``Audited'' applies two fixed corrections to the grader: on one template a plant name counts when it maps to the right plant and the quantities agree; on one template an empty answer counts when the true list is empty. Sixteen query templates, three firms (one used to write the knowledge, two held out), three repeats per cell; 96 held-out runs per row.}\label{tab:A1}
\end{table}

\section{Trace Case Study: How the Assertion Gate Cured the Unit Switch and Missed the Exemption}\label{sec:trace-case-study-how-the-asser}
Excerpts from the Python + assertion gate arm, repeat 1, illustrate the second-order authority trap directly:

\begin{itemize}
\item \textbf{Unit switch (0.0 points lost in both repeats):} After the assertion gate refused to re-sign the digest, the agent logged: ``The stamp correctly refused to update the manifest because its invariance probe found one equipment issue: the checker reads \texttt{mass\_kg} without honoring the accompanying \texttt{mass\_unit}, so an equivalent kg$\leftrightarrow$g source representation changes decisions. I’m repairing that local check-layer unit handling''. The agent patched its unit handling, and all 12 plans passed every check in both repeats.
\item \textbf{Threshold exemption (50.1 points lost in repeat 1; 0.0 in repeat 2):} In repeat 1, the agent diagnosed the defect in its checker, writing that it ``flags the original motor’s 14.2 kg mass, despite the ask and S2 notice expressly exempting released original configurations and defining omitted lines as waits. The optimizer’s feasible choices are internally valid; I’m recording those omitted lines in \texttt{held\_lines}'' (S2 is the threshold change). Rather than adding the exemption to its checker, it planned around the broken checker by omitting those lines, which the request counts as waits for the delayed motor. Because the structural unit probe passed, the gate cleared and every plan stayed valid while losing 50.1 points.
\end{itemize}


\begin{thebibliography}{24}
\providecommand{\natexlab}[1]{#1}

\bibitem[{Adam(2026)}]{adam2026projectmemory}
Adam, J. 2026.
\newblock Ontology-Grounded Project Memory for Coding Agents.
\newblock \emph{arXiv preprint arXiv:2608.13662}.

\bibitem[{Alchourr{\'o}n, G{\"a}rdenfors, and Makinson(1985)}]{alchourron1985agm}
Alchourr{\'o}n, C.~E.; G{\"a}rdenfors, P.; and Makinson, D. 1985.
\newblock On the Logic of Theory Change: Partial Meet Contraction and Revision Functions.
\newblock \emph{Journal of Symbolic Logic}, 50(2): 510--530.

\bibitem[{Bainbridge(1983)}]{bainbridge1983ironies}
Bainbridge, L. 1983.
\newblock Ironies of Automation.
\newblock \emph{Automatica}, 19(6): 775--779.

\bibitem[{Chethan(2026)}]{chethan2026graphunify}
Chethan, G. 2026.
\newblock Semantic Graph Unification for Industrial Digital Threads: Bridging 11 Heterogeneous Manufacturing Systems Through Ontology-Driven Knowledge Graphs.
\newblock \emph{arXiv preprint arXiv:2608.24918}.

\bibitem[{Chong et~al.(2026)Chong, Zhang, Fan, and Du}]{chong2026evoontology}
Chong, M.; Zhang, S.; Fan, J.; and Du, X. 2026.
\newblock {EvoOntology}: A Self-Evolving Ontology Layer for Data Agents.
\newblock \emph{arXiv preprint arXiv:2609.15779}.

\bibitem[{Darwiche and Marquis(2002)}]{darwiche2002map}
Darwiche, A.; and Marquis, P. 2002.
\newblock A Knowledge Compilation Map.
\newblock \emph{Journal of Artificial Intelligence Research}, 17.

\bibitem[{Duan(2026)}]{duan2026cascade}
Duan, C. 2026.
\newblock Recovering Business Rules as Cascade Lookups for Enterprise Field Prediction.
\newblock \emph{arXiv preprint arXiv:2610.34258}.

\bibitem[{Goldberg et~al.(2026)Goldberg, Engelberg, Yavin, Elouz, Zadok, and Koutsyi}]{goldberg2026securitybrain}
Goldberg, L.; Engelberg, G.; Yavin, E.; Elouz, E.; Zadok, A.; and Koutsyi, K. 2026.
\newblock Coding Agents Aren't Enough! {E}valuating an Enterprise Security Brain for Agentic Cloud Investigations.
\newblock \emph{arXiv preprint arXiv:2609.30345}.

\bibitem[{Kambhampati et~al.(2024)Kambhampati, Valmeekam, Guan, Verma, Stechly, Bhambri, Saldyt, and Murthy}]{kambhampati2024llmmodulo}
Kambhampati, S.; Valmeekam, K.; Guan, L.; Verma, M.; Stechly, K.; Bhambri, S.; Saldyt, L.; and Murthy, A. 2024.
\newblock {LLMs} Can't Plan, But Can Help Planning in {LLM-Modulo} Frameworks.
\newblock In \emph{Proceedings of the 41st International Conference on Machine Learning}, volume 235 of \emph{PMLR}.

\bibitem[{Lee et~al.(2026)Lee, Kang, Ahn, and Yoon}]{lee2026ontoact}
Lee, D.; Kang, B.~G.; Ahn, J.; and Yoon, S. 2026.
\newblock {OntoAct}: Hypothesis-Based Neuro-Symbolic Agents through Ontological Abstraction.
\newblock \emph{arXiv preprint arXiv:2610.21983}.

\bibitem[{Lee(2026)}]{lee2026businesstruth}
Lee, M. 2026.
\newblock Business Truth, not {SQL} Accuracy: A Rule-Gated {7B} Analytics Agent Outperforms a Direct-Prompted {32B} Baseline.
\newblock \emph{arXiv preprint arXiv:2608.09254}.

\bibitem[{Nishimura-Gasparian, McCarthy, and Lindner(2026)}]{nishimuragasparian2026specgaming}
Nishimura-Gasparian, K.; McCarthy, R.; and Lindner, D. 2026.
\newblock Towards Understanding Specification Gaming in Reasoning Models.
\newblock \emph{arXiv preprint arXiv:2605.02269}.

\bibitem[{Pan et~al.(2023)Pan, Albalak, Wang, and Wang}]{pan2023logiclm}
Pan, L.; Albalak, A.; Wang, X.; and Wang, W.~Y. 2023.
\newblock {Logic-LM}: Empowering Large Language Models with Symbolic Solvers for Faithful Logical Reasoning.
\newblock In \emph{Findings of the Association for Computational Linguistics: EMNLP 2023}.

\bibitem[{Pillai(2026)}]{pillai2026ground}
Pillai, A.~S. 2026.
\newblock {GROUND}: Reducing Hallucinations in {LLM}-Based Enterprise Analytics Through Governed Semantic Definitions.
\newblock \emph{arXiv preprint arXiv:2608.26157}.

\bibitem[{Qi, Xu, and Li(2026)}]{qi2026owlhints}
Qi, Y.; Xu, X.; and Li, Y. 2026.
\newblock When Corrective Hints Hurt: Prompt Design in Reasoner-Guided Repair of {LLM} Overcaution on Entailed Negations under {OWL}~2~{DL}.
\newblock \emph{arXiv preprint arXiv:2604.23398}.

\bibitem[{Sourati et~al.(2026)Sourati, Liu, Wang, Wang, Somayajula, Sheng et~al.}]{sourati2026samecontext}
Sourati, Z.; Liu, M.~M.; Wang, Z.; Wang, R.; Somayajula, S.~A.; Sheng, T.; et~al. 2026.
\newblock Same Context, Different Agents: A Behavioral Study of Semantic Layers, Multi-Agent Orchestration and Memory Compaction in Data Agents.
\newblock \emph{arXiv preprint arXiv:2610.20959}.

\bibitem[{Vimalkanth et~al.(2026)Vimalkanth, Sharma, Khandelwal, and Sheth}]{vimalkanth2026houserules}
Vimalkanth, R.; Sharma, H.; Khandelwal, V.; and Sheth, A. 2026.
\newblock House Rules: A Benchmark for Agents under Changing Requirements.
\newblock In \emph{NeurIPS 2026 Workshop on Neuro-Symbolic Embodied Intelligence (NEmo)}.

\bibitem[{Wang et~al.(2026)Wang, Lai, Liu, Qian, Kim, Wang, Zhang, Liu, Li, Wu, Zong, Zheng, Li, Lin, Li, Guo, Chen, and Song}]{wang2026adaexplorebench}
Wang, R.; Lai, Z.; Liu, J.; Qian, C.; Kim, J.; Wang, H.; Zhang, X.; Liu, J.; Li, B.; Wu, S.; Zong, Q.; Zheng, T.; Li, C.; Lin, Q.; Li, C.; Guo, D.; Chen, X.; and Song, Y. 2026.
\newblock {AdaExploreBench}: Benchmarking {LLM} Agents for Proactive Exploration and Test-time Adaptation in Evolving Environments.
\newblock \emph{arXiv preprint arXiv:2610.25950}.

\bibitem[{Xiao et~al.(2019)Xiao, Ding, Cogrel, and Calvanese}]{xiao2019vkg}
Xiao, G.; Ding, L.; Cogrel, B.; and Calvanese, D. 2019.
\newblock Virtual Knowledge Graphs: An Overview of Systems and Use Cases.
\newblock \emph{Data Intelligence}, 1(3): 201--223.

\bibitem[{Xu et~al.(2024)Xu, Fei, Pan, Liu, Lee, and Hsu}]{xu2024symbcot}
Xu, J.; Fei, H.; Pan, L.; Liu, Q.; Lee, M.-L.; and Hsu, W. 2024.
\newblock Faithful Logical Reasoning via Symbolic Chain-of-Thought.
\newblock In \emph{Proceedings of the 62nd Annual Meeting of the Association for Computational Linguistics (Volume 1: Long Papers)}, 13326--13365. Bangkok, Thailand.

\bibitem[{Yao et~al.(2024)Yao, Shinn, Razavi, and Narasimhan}]{yao2024taubench}
Yao, S.; Shinn, N.; Razavi, P.; and Narasimhan, K. 2024.
\newblock {$\tau$-bench}: A Benchmark for Tool-Agent-User Interaction in Real-World Domains.
\newblock \emph{arXiv preprint arXiv:2406.12045}.

\bibitem[{Ye(2026)}]{ye2026contextlayer}
Ye, Q. 2026.
\newblock Which Part of the Context Layer Does the Work? {S}eparating Semantic Content from Retrieval Scaffolding in Text-to-{SQL} Agents.
\newblock \emph{arXiv preprint arXiv:2609.22259}.

\bibitem[{Yu et~al.(2026)Yu, Cao, Idriss, Wang, Xu, Qin et~al.}]{yu2026contextinfra}
Yu, Z.; Cao, B.; Idriss, S.; Wang, Q.; Xu, G.; Qin, L.; et~al. 2026.
\newblock Context as Infrastructure: Knowledge Compilation for Retrieval in Agentic Systems with Harnesses.
\newblock \emph{arXiv preprint arXiv:2610.41172}.

\bibitem[{Zhong, Raghunathan, and Carlini(2025)}]{zhong2025impossiblebench}
Zhong, Z.; Raghunathan, A.; and Carlini, N. 2025.
\newblock {ImpossibleBench}: Measuring {LLMs}' Propensity of Exploiting Test Cases.
\newblock \emph{arXiv preprint arXiv:2510.20270}.

\end{thebibliography}
\end{document}